\documentclass[letterpaper]{article}
\usepackage{aaai2027}
\usepackage[hyphens]{url}
\usepackage{graphicx}
\usepackage{natbib}
\usepackage{caption}
\usepackage{booktabs}
\usepackage{multirow}
\usepackage{amsmath}
\usepackage{amssymb}
\usepackage{pifont}
\newcommand{\cmark}{\ding{51}}
\newcommand{\xmark}{\ding{55}}

\title{HelioBench: A Multispectral Remote Sensing Vision-Language
Benchmark for Photovoltaic Assessment and Energy Reasoning}

\author{
    Kan Wei\textsuperscript{\rm 1,2,3,4}\thanks{Equal contribution.},
    Hengyu Lin\textsuperscript{\rm 5,*},
    Xukun Zhu\textsuperscript{\rm 6,*},
    Jiahui Cui\textsuperscript{\rm 1,2,3,4},
    Yanru Wang\textsuperscript{\rm 7},\\
    Lang Sun\textsuperscript{\rm 1,2,3,4},
    Luxiao Xu\textsuperscript{\rm 1,2,3,4},
    Zhan Chen\textsuperscript{\rm 1,2,3,4},
    Min He\textsuperscript{\rm 8}\thanks{Corresponding authors.},
    Yinglu Liu\textsuperscript{\rm 1,2,3,4},\\
    Haoran Zhou\textsuperscript{\rm 1,2,3,4},
    Lei Wang\textsuperscript{\rm 1,2,3,4},
    Xinyu Zhao\textsuperscript{\rm 1,2,3,4},
    Jing Yao\textsuperscript{\rm 1,9,$\dagger$}
}

\affiliations{
    \textsuperscript{\rm 1}
    Aerospace Information Research Institute (AIR),
    Chinese Academy of Sciences (CAS), Beijing, China\\
    \textsuperscript{\rm 2}
    Key Laboratory of Target Cognition and Application Technology (TCAT), Beijing, China\\
    \textsuperscript{\rm 3}
    University of Chinese Academy of Sciences (UCAS), Beijing, China\\
    \textsuperscript{\rm 4}
    School of Electronic, Electrical and Communication Engineering,
    UCAS, Beijing, China\\
    \textsuperscript{\rm 5}
    School of Environment, Tsinghua University, Beijing, China\\
    \textsuperscript{\rm 6}
    College of Computer Science and Technology, Zhejiang University, Hangzhou, China\\
    \textsuperscript{\rm 7}
    School of Computer Science, University of Bristol, Bristol, United Kingdom\\
    \textsuperscript{\rm 8}
    Department of Earth System Science, Tsinghua University, Beijing, China\\
    \textsuperscript{\rm 9}
    State Key Laboratory of Remote Sensing and Digital Earth, AIR, CAS
}

\begin{document}

\maketitle

\begin{abstract}

Vision-language models (VLMs) are now widely applied in Earth observation, yet their ability to understand photovoltaic (PV) infrastructure and support energy-oriented assessment remains unevaluated, and whether the additional bands of multispectral imagery can be exploited for such understanding is untested.
To fill this gap, we introduce \textbf{HelioBench}, a multispectral remote sensing vision-language benchmark for global PV assessment and energy reasoning. HelioBench contains 6,374 Sentinel-2 images, with 26,397 Question Answering (QA) pairs in the Instruct set and 7,138 QA pairs in the Bench set, and has three characteristics: 1) \textbf{Global and long-term}: the imagery spans six continents and covers observations from 2018 to 2026; 2) \textbf{Type-diverse and multispectral}: it covers major PV deployment types using 12-band imagery beyond conventional RGB inputs; and 3) \textbf{Multi-task}: 23 tasks evaluate five capabilities, from scene understanding and spatial grounding to temporal analysis and energy-benefit reasoning. We evaluate 13 general-purpose and remote-sensing VLMs, revealing substantial limitations in quantitative assessment, grounding, energy reasoning, and structured instruction following. Instruction fine-tuning on HelioBench raises Qwen3.5-9B from 23.0\% to 50.7\% average accuracy and produces more balanced accuracy across PV categories.
The task-dependent gains from multispectral fine-tuning highlight the value of HelioBench in making explicit how modern VLMs can better exploit spectral evidence for PV understanding.
\end{abstract}

\begin{links}
    \link{Code}{https://github.com/Weikan0425/HelioBench}
\end{links}

\section{Introduction}

\begin{table*}[t]
\centering
\setlength{\tabcolsep}{3pt}
\renewcommand{\arraystretch}{1.10}

{\fontsize{9pt}{10.5pt}\selectfont
\begin{tabular}{@{}l|c|ccc|cc|ccccc@{}}
\toprule
\textbf{Dataset}
& \textbf{Domain}
& \textbf{Samples}
& \textbf{Text}
& \textbf{Tasks}
& \textbf{MS}
& \textbf{MT}
& \textbf{Recognition}
& \textbf{Localization}
& \textbf{Quantification}
& \textbf{Temporal}
& \textbf{Phys.} \\
\midrule

RSVQA
& General
& 11.4K
& 1.14M
& 1
& \xmark
& \xmark
& \cmark
& \xmark
& \cmark
& \xmark
& \xmark \\

VRSBench
& General
& 29.6K
& 205.3K
& 3
& \xmark
& \xmark
& \cmark
& \cmark
& \cmark
& \xmark
& \xmark \\

RS5M
& General
& 5M
& 5M
& 1
& \xmark
& \xmark
& \cmark
& \xmark
& \xmark
& \xmark
& \xmark \\

GeoChat
& General
& 120K
& 318K
& 9
& \xmark
& \xmark
& \cmark
& \cmark
& \cmark
& \xmark
& \xmark \\

GEOBench-VLM
& General
& 3.2K
& 16K
& 31
& \cmark
& \cmark
& \cmark
& \cmark
& \cmark
& \cmark
& \xmark \\

OmniEarth
& General
& 9.3K
& 44.2K
& 28
& \cmark
& \cmark
& \cmark
& \cmark
& \cmark
& \cmark
& \xmark \\

\midrule

RSCC
& Disaster
& 124.7K
& 62.4K
& 1
& \xmark
& \cmark
& \xmark
& \xmark
& \xmark
& \cmark
& \xmark \\

DisasterM3
& Disaster
& 27.0K
& 123K
& 9
& \xmark
& \cmark
& \cmark
& \cmark
& \cmark
& \cmark
& \xmark \\

DICQ
& Disaster
& 136.7K
& 68.3K
& 1
& \xmark
& \cmark
& \cmark
& \cmark
& \cmark
& \cmark
& \xmark \\

AgroMind
& Agriculture
& 20.9K
& 28.5K
& 13
& \xmark
& \xmark
& \cmark
& \cmark
& \cmark
& \xmark
& \xmark \\

AgriCoT
& Agriculture
& 4.5K
& 4.5K
& 15
& \xmark
& \xmark
& \cmark
& \cmark
& \cmark
& \xmark
& \xmark \\

LithoBench
& Lithology
& 112.2K
& 10K
& 5
& \xmark
& \xmark
& \cmark
& \xmark
& \xmark
& \xmark
& \xmark \\

\midrule

\textbf{HelioBench}
& Energy
& 6.4K
& 33.5K
& 23
& \cmark
& \cmark
& \cmark
& \cmark
& \cmark
& \cmark
& \cmark \\

\bottomrule
\end{tabular}
}

\caption{
Comparison of HelioBench with existing remote-sensing vision-language datasets.
MS and MT denote multispectral and multitemporal imagery, respectively.
Phys. denotes physically parameterized application reasoning.
}
\label{tab1:com_datasets}
\end{table*}

Solar photovoltaics (PV) are a principal pathway toward low-carbon power systems and climate mitigation
\citep{kabir2018solar,kannan2016solar,zhang2025worldwide}.
Their rapid expansion creates growing demand for reliable information on installation locations, spatial extents, temporal dynamics, and energy-carbon benefits.
Remote sensing (RS) has supported the full PV lifecycle, from large-scale asset mapping and temporal monitoring
\citep{kruitwagen2021global,chen2024uncovering,zeng2025global}
to siting analysis, capacity assessment, and electricity-generation estimation
\citep{gassar2021review,joshi2021high,li2024deep,lodhi2025advancing}.
However, these applications remain largely fragmented into task-specific pipelines with separate models and evaluation protocols.
A unified AI framework that connects visual observations with temporal changes, physical quantities, and environmental implications is still lacking.

The emergence of vision-language models (VLMs) offers a new paradigm for RS analysis~\citep{radford2021learning, li2023blip}.
Their capabilities in instruction following~\citep{zhang2024rs5m}, visual question answering~\citep{hu2025rsgpt}, spatial grounding~\citep{kuckreja2024geochat}, and multi-step reasoning could support interactive PV assessment beyond conventional detection and segmentation~\citep{guo2025solar, deng2026panel}.
RS-oriented VLMs and datasets have also begun to support image-text retrieval, captioning, visual question answering, and grounded conversation for overhead imagery.
Nevertheless, existing general-purpose and RS-oriented benchmarks predominantly rely on RGB imagery and emphasize generic scene understanding or perception-centric tasks~\citep{li2024vrsbench,danish2025geobench}.
Whether VLMs can support physically grounded reasoning for renewable-energy infrastructure, and how multispectral observations contribute to such tasks, remain insufficiently evaluated.

PV assessment presents a distinctive challenge because installations must be interpreted through both spatial patterns and spectral responses.
Spectral observations and PV-sensitive indices provide complementary evidence for distinguishing PV modules from visually similar surfaces
\citep{jorges2023detection,zeng2025global}.
This combination of spectral complexity and energy-domain reasoning makes PV infrastructure a suitable testbed for examining whether VLMs can progress from visual perception to physically grounded energy assessment.

To fill this gap, we introduce \textbf{HelioBench}, a multispectral RS vision-language benchmark for global PV assessment and energy reasoning. Our goal is to provide a unified testbed for examining whether VLMs can progress from PV perception and spatial localization to quantitative, temporal, and energy-oriented assessment. HelioBench contains 6,374 globally distributed 12-band Sentinel-2 images acquired between 2018 and 2026, together with 26,397 QA pairs in the Instruct set and 7,138 QA pairs in the Bench set. Based on unified geospatial and physical annotations, we organize 23 tasks into five capability dimensions: scene understanding, quantitative assessment, spatial grounding, temporal understanding, and energy reasoning. We further benchmark 13 general-purpose and RS-oriented VLMs, fine-tune representative models to establish domain-specific baselines, and investigate how multispectral information can be incorporated through multi-image prompting and supervised adaptation~\citep{marimo2025beyond}. These evaluations are designed to systematically characterize current model capabilities and limitations across PV categories, instance densities, reasoning tasks, and spectral-utilization strategies.

Our main contributions are summarized as follows:

\begin{itemize}
    \item We introduce \textbf{HelioBench}, a global and long-term multispectral benchmark containing 6,374 Sentinel-2 images and 33,535 QA pairs across diverse PV types and deployment environments.

    \item We establish a unified taxonomy of 23 tasks across five capability dimensions, connecting PV perception and spatial grounding with quantitative, temporal, and energy-benefit reasoning.

    \item We systematically evaluate 13 VLMs and analyze their performance across PV types, instance densities, and multispectral utilization strategies. The results expose a clear domain gap and demonstrate the value of HelioBench for model evaluation and domain-specific fine-tuning.

\end{itemize}

\begin{figure*}[t]
  \centering
  \includegraphics[width=1.0\linewidth]{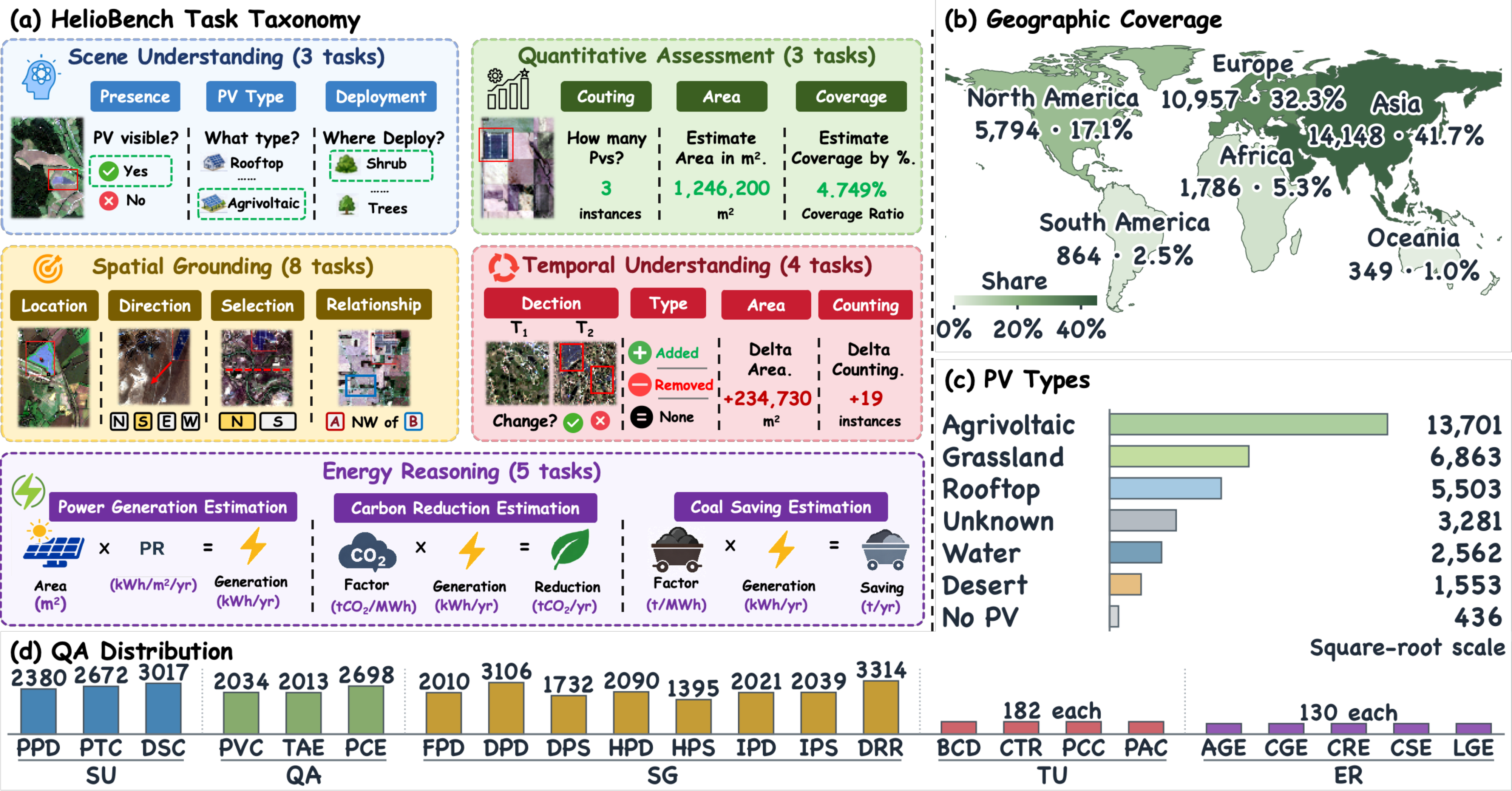}
  \caption{Overview and statistics of \textbf{HelioBench},
including (a) task taxonomy, (b) geographic coverage,
(c) PV type distribution, and (d) task-wise QA distribution. Distributions count QA--image records, with each
bi-temporal QA associated with two images.}
  \label{fig:overview}
\end{figure*}

\section{Related Work}

\begin{figure*}[t]
  \centering
  \includegraphics[width=1.0\linewidth]{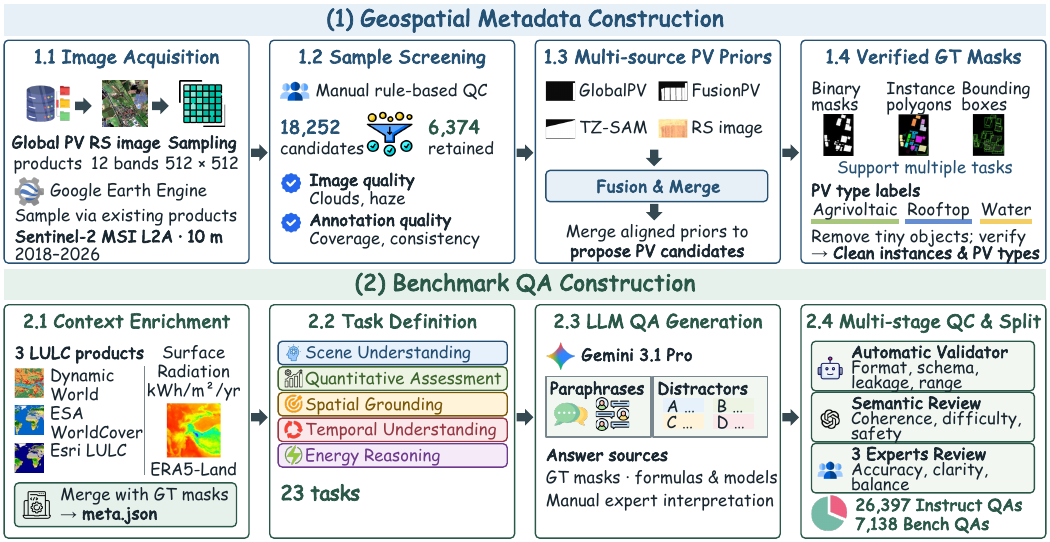}
  \caption{Overview of the construction of \textbf{HelioBench}.}
  \label{fig:workflow}
\end{figure*}

\noindent\textbf{General Vision-language Models.}
With the rapid progress of large language models, VLMs have evolved from image-text representation learning to instruction-following multimodal reasoning. Early contrastive and generative frameworks, such as CLIP~\citep{radford2021learning}, Flamingo~\citep{alayrac2022flamingo}, BLIP-2~\citep{li2023blip}, and LLaVA~\citep{liu2023visual}, have demonstrated strong transferability in visual recognition, captioning, and visual question answering. Recent frontier models further extend this paradigm to long-context, dynamic-resolution, and multi-modal interaction, as exemplified by GPT-4o~\cite{achiam2023gpt}, Gemini~\citep{team2023gemini}, Qwen2.5-VL~\citep{hui2024qwen2}, and InternVL3~\citep{zhu2025internvl3}. These models provide a powerful foundation for natural-language-driven visual analysis. However, their training data and evaluation protocols are largely dominated by natural images, documents, and web-scale visual content. Consequently, their performance in RS remains difficult to interpret, as success on generic multimodal benchmarks does not necessarily translate to reliable reasoning over overhead observations.

\noindent\textbf{Remote Sensing Vision-Language Benchmarks.}
The RS community has developed diverse vision-language datasets and benchmarks to adapt and evaluate general VLMs for geospatial tasks. Early efforts, including RSVQA~\citep{lobry2020rsvqa,lobry2021rsvqa}, RS5M/GeoRSCLIP~\citep{zhang2024rs5m}, RemoteCLIP~\citep{liu2024remoteclip}, and GeoChat~\citep{kuckreja2024geochat}, support RS recognition, retrieval, visual question answering, and grounded interaction. More comprehensive benchmarks listed in Tab.~\ref{tab1:com_datasets}, such as VRSBench~\citep{li2024vrsbench}, GEOBench-VLM~\citep{danish2025geobench}, and OmniEarth~\citep{fu2026omniearth}, further evaluate localization, quantitative analysis, and temporal understanding. Recent studies increasingly extend this paradigm to specific domains: RSCC~\citep{chen2026rscc}, DICQ~\citep{sun2026changequery}, and DisasterM3~\citep{wang2026disasterm3} target disaster assessment; AgriCoT~\citep{wen2025agricot} and AgroMind~\citep{li2026can} focus on agriculture; and LithoBench~\citep{wang2026lithobench} addresses lithology interpretation. PV-oriented efforts, including PVAL~\citep{guo2025solar} and PANEL~\citep{deng2026panel}, explore task-specific detection and localization. However, they do not provide a comprehensive benchmark spanning the broader PV assessment workflow. Moreover, the contribution of multispectral observations to VLM-based PV understanding remains insufficiently evaluated. HelioBench addresses these gaps through a unified multispectral benchmark covering PV perception, spatiotemporal assessment, and physically parameterized energy reasoning.

\section{HelioBench Dataset}

As shown in Fig.~\ref{fig:overview}, \textbf{HelioBench} comprises globally distributed 12-band Sentinel-2 imagery acquired from May 2018 to March 2026 and standardized to 10\,m resolution. It organizes 23 tasks across five dimensions, following the workflow from scene interpretation to energy-benefit estimation.
Fig.~\ref{fig:overview} further summarizes the geographic coverage,
PV type distribution, and task-wise QA distribution.

\subsection{Task Definition}

\begin{table*}[t]
\centering
\footnotesize
\setlength{\tabcolsep}{2pt}
\renewcommand{\arraystretch}{1.08}
\begin{tabular*}{\textwidth}{
    @{\extracolsep{\fill}}l
    c cccc ccc ccc cccc cc @{}
}
\toprule
& \multicolumn{1}{c}{\textbf{SU}}
& \multicolumn{4}{c}{\textbf{QA}}
& \multicolumn{3}{c}{\textbf{SG}}
& \multicolumn{3}{c}{\textbf{TU}}
& \multicolumn{4}{c}{\textbf{ER}}
& \multicolumn{2}{c}{\textbf{Overall}} \\
\cmidrule(lr){2-2}
\cmidrule(lr){3-6}
\cmidrule(lr){7-9}
\cmidrule(lr){10-12}
\cmidrule(lr){13-16}
\cmidrule(lr){17-18}
\textbf{Model}
& Acc$\uparrow$
& Acc$\uparrow$ & PVC$\downarrow$ & TAE$\downarrow$ & PCE$\downarrow$
& Acc$\uparrow$ & Box$\uparrow$ & Mask$\uparrow$
& Acc$\uparrow$ & PCC$\downarrow$ & PAC$\downarrow$
& Acc$\uparrow$ & Elec.$\downarrow$ & CO$_2$$\downarrow$ & Coal$\downarrow$
& Mic.$\uparrow$ & Mac.$\uparrow$ \\
\midrule

\multicolumn{18}{l}{\textit{General closed-source models}} \\
GPT-5.5
& 52.1 & 32.8 & 2.95 & 4.79 & 1.94
& 21.0 & 18.7 & \textbf{14.0}
& 40.9 & 3.06 & 6.53
& 22.2 & 8.08 & 4.17 & 2.46
& 30.9 & 29.1 \\
Qwen3.7-Plus
& 50.2 & 28.4 & 2.41 & 5.96 & 2.28
& 16.5 & 4.5 & 7.0
& 34.3 & 3.04 & 7.27
& 10.2 & 8.38 & 5.05 & 2.68
& 26.2 & 23.0 \\
\midrule

\multicolumn{18}{l}{\textit{General open-source models}} \\
MiMo-V2.5
& 43.2 & 23.2 & 2.78 & 7.50 & 3.06
& 14.0 & 4.8 & 5.3
& 30.8 & 3.05 & 13.54
& 11.4 & 9.21 & 97.41 & 5.15
& 22.5 & 20.2 \\
Gemma-4-31B-IT
& 45.1 & 28.4 & 2.99 & 7.54 & 2.09
& 16.9 & 3.8 & 5.3
& 32.7 & 3.51 & 5.59
& 10.3 & 7.85 & 5.27 & 2.48
& 25.2 & 22.0 \\
Qwen3.5-9B
& 45.6 & 23.0 & 3.71 & 5.07 & 2.95
& 15.7 & 7.6 & 7.4
& 28.3 & 5.72 & 4.81
& 5.1 & 9.24 & 5.82 & 3.40
& 23.0 & 19.3 \\
Qwen3.5-27B
& 44.7 & 30.0 & 2.40 & 3.60 & 2.03
& 16.6 & 9.1 & \underline{9.2}
& 33.5 & 3.25 & 4.69
& 6.6 & 8.75 & 5.21 & 2.70
& 25.0 & 21.7 \\
Qwen3.5-35B-A3B
& 46.2 & 31.1 & 3.75 & 4.91 & 1.59
& 14.7 & 4.4 & 5.8
& 33.2 & 3.35 & 8.71
& 11.5 & 8.05 & 5.02 & 2.49
& 25.0 & 22.2 \\
InternVL3.5-8B
& 45.4 & 16.9 & 5.73 & 3.42 & 6.28
& 11.9 & 3.1 & 3.7
& 24.7 & 3.90 & 5.17
& 6.0 & 9.21 & 5.54 & 2.90
& 20.1 & 17.1 \\
\midrule

\multicolumn{18}{l}{\textit{Remote sensing-specialized models}} \\
VHM-7B
& 39.9 & 25.2 & 7.19 & 6.61 & 3.31
& 5.1 & 3.5 & 2.4
& 2.5 & 8.25 & 5.09
& 1.8 & 9.24 & 12.07 & 38.85
& 15.8 & 10.2 \\
GeoChat-7B
& 39.4 & 8.7 & 11.30 & 3.48 & 27.87
& 5.0 & 3.9 & 2.9
& 4.9 & 52.42 & 5.24
& 2.9 & 9.34 & 5.53 & 2.84
& 12.8 & 9.2 \\
EarthDial-RGB
& 40.5 & 18.8 & 3.54 & 3.59 & 16.21
& 5.2 & 9.2 & 5.8
& 25.0 & 3.97 & 5.31
& 2.5 & 9.25 & 5.57 & 2.87
& 15.9 & 13.7 \\
EarthDial-MS
& 11.9 & 14.0 & 2.34 & 3.58 & 8.88
& 0.1 & 0.0 & 0.0
& 7.1 & -- & 5.24
& 2.9 & 9.15 & 5.56 & 2.86
& 5.7 & 5.1 \\
SkySenseGPT-7B
& 36.6 & 17.4 & 2.18 & 4.23 & 5.33
& 4.8 & 1.5 & 0.6
& 20.1 & 3.76 & 6.01
& 1.4 & 9.76 & 7.39 & 4.04
& 14.3 & 11.9 \\
\midrule

\multicolumn{18}{l}{\textit{RGB fine-tuned models}} \\
Qwen3.5-9B
& 76.9 & \textbf{61.3} & 1.55 & \textbf{1.32} & \underline{0.46}
& \underline{37.3} & \textbf{31.7} & 6.8
& 48.4 & \underline{2.64} & \underline{3.61}
& \underline{28.3} & \underline{5.09} & \underline{2.75} & \underline{1.53}
& \underline{49.9} & \underline{43.8} \\
InternVL3.5-8B
& \underline{77.5} & 57.5 & \underline{1.45} & 1.55 & 0.54
& 35.5 & 28.5 & 7.1
& \underline{48.9} & 2.85 & 3.89
& 27.5 & 5.66 & 3.49 & 1.78
& 48.4 & 42.6 \\
\midrule

\multicolumn{18}{l}{\textit{MSI fine-tuned models}} \\
Qwen3.5-9B
& \textbf{78.0} & \underline{60.2} & 1.61 & \underline{1.36} & \textbf{0.45}
& \textbf{37.5} & \underline{29.4} & 6.5
& \textbf{51.1} & \textbf{2.53} & \textbf{3.49}
& \textbf{34.9} & \textbf{4.76} & \textbf{2.69} & \textbf{1.35}
& \textbf{50.7} & \textbf{45.6} \\
InternVL3.5-8B
& 76.3 & \underline{60.2} & \textbf{1.42} & 1.45 & 0.49
& 36.3 & 28.4 & 6.4
& 41.2 & 3.11 & 4.12
& 26.6 & 5.24 & 3.98 & 1.97
& 48.5 & 41.6 \\
\bottomrule
\end{tabular*}

\caption{Evaluation on HelioBench.
Acc/Mic. and Mac. denote micro- and macro-accuracy, respectively. Box/Mask report mIoU, and numerical tasks report MAE.
A dash indicates undefined MAE due to the absence of valid predictions.
Best and second-best results are bolded and underlined.}
\label{tab:heliobench_main_results}
\end{table*}

\noindent\textbf{Scene Understanding.}
PV Presence Detection (PPD), PV Type Classification (PTC), and Deployment Scene Classification (DSC) characterize whether PV installations are present, their major configurations, and deployment environments, providing the semantic basis for subsequent assessment.

\noindent\textbf{Quantitative Assessment.}
PV Counting (PVC), Total PV Area Estimation (TAE), and PV Coverage Estimation (PCE) evaluate whether VLMs can convert visual observations into measurable quantities. PVC measures instance-level numeracy, while TAE and PCE assess absolute and relative spatial extent. Reference answers are derived from instance polygons and geospatial resolution.

\noindent\textbf{Spatial Grounding.}
Eight tasks evaluate exhaustive localization, conditional target selection, and spatial relations. Full PV Detection (FPD) localizes all installations using bounding boxes. Directional PV Detection (DPD) and Directional PV Segmentation (DPS) impose cardinal-direction constraints, whereas Half-image PV Detection (HPD) and Half-image PV Segmentation (HPS) restrict targets to a specified image half. Instance-level PV Detection (IPD) and Instance-level PV Segmentation (IPS) localize a designated instance among multiple candidates. Directional Relationship Reasoning (DRR) assesses relative spatial relations between installations.

\noindent\textbf{Temporal Understanding.}
Given bi-temporal observations, Binary Change Detection (BCD) determines whether change occurs, while Change Type Recognition (CTR) identifies additions, removals, or unchanged installations. PV Count Change Estimation (PCC) and PV Area Change Estimation (PAC) quantify changes in instance number and spatial extent, extending binary recognition toward richer characterization of PV deployment dynamics.

\noindent\textbf{Energy Reasoning.}
Area-based Generation Estimation (AGE) infers annual electricity generation from PV area and provided physical parameters, whereas Capacity-based Generation Estimation (CGE) uses installed-capacity density. Carbon Reduction Estimation (CRE) and Coal Saving Estimation (CSE) convert generation into environmental benefits. Largest-instance Generation Estimation (LGE) combines instance selection, geometric measurement, and numerical reasoning to estimate the generation potential of the largest installation. All tasks are programmatically constructed from image-derived measurements and metadata, emphasizing grounded calculation rather than external knowledge recall.

\subsection{Dataset Construction Pipeline}

As illustrated in Fig.~\ref{fig:workflow}, HelioBench is constructed in two stages: \emph{geospatial metadata construction} and \emph{benchmark QA construction}. We collect 18,252 globally distributed Sentinel-2 L2A tiles through Google Earth Engine~\citep{zhao2021progress}, each containing 12 spectral bands over a $512\times512$ region at 10\,m resolution. Images with more than 5\% cloud coverage are excluded. Because existing PV products differ in coverage, temporal currency, and boundary quality, their polygons are used only as annotation priors. After screening image quality and annotation consistency, 6,374 samples are retained. All source imagery and auxiliary products are obtained from publicly accessible platforms under their respective terms of use, with source provenance, acquisition time, and redistribution status recorded for each sample.

Candidate polygons from GlobalPV~\citep{li2025global}, FusionPV~\citep{zeng2025global}, and TZ-SAM~\citep{phillpott2024solar} are aligned with the Sentinel-2 grid and merged to improve coverage. Connected PV components smaller than 10 pixels are removed, and the remaining annotations are manually verified to correct spatial offsets, remove false detections, recover missing installations, and validate PV types. The resulting binary masks, instance polygons, bounding boxes, and semantic labels provide deterministic supervision for instance counts, physical areas, and coverage ratios.

The verified annotations are further integrated with Dynamic World~\citep{brown2022dynamic}, ESA WorldCover~\citep{zanaga2022esa}, ESRI land-cover products~\citep{venter2022global}, and ERA5-Land surface-radiation data~\citep{martens2020evaluating}. These geometric, semantic, temporal, and environmental attributes are organized into unified metadata, from which 23 tasks are instantiated across scene understanding, quantitative assessment, spatial grounding, temporal understanding, and energy reasoning. Gemini 3.1 Pro is used only for linguistic diversification and distractor generation, whereas correct answers are derived from verified annotations, deterministic operations, physical formulations, or expert interpretation.

All QA pairs undergo automatic checks for schema validity, geometric consistency, numerical correctness, and split leakage, followed by LLM-assisted ambiguity screening and review by domain experts. To prevent data leakage, all QA pairs derived from the same image or temporal sequence are strictly assigned to a single subset. The Instruct and Bench sets share no PV sites,
with a minimum cross-split site distance of 5.03 km. All source data are publicly available and license-compliant; derived annotations, QA pairs, splits, and code will be released where permitted. The final dataset contains 26,397 training and 7,138 benchmark QA pairs.

\section{Benchmark Experiments}

\noindent\textbf{Implementation Setting.}
We evaluate 13 representative VLMs under the zero-shot setting, grouped into three categories. The general closed-source models include GPT-5.5~\citep{singh2025openai} and Qwen3.7-Plus~\citep{team2026qwen3}. The general open-source models comprise MiMo-V2.5~\citep{team2026mimo}, Gemma-4-31B-IT~\citep{team2026gemma}, Qwen3.5-9B/27B/35B-A3B~\citep{team2026qwen35omni}, and InternVL3.5-8B. We further benchmark five remote-sensing-specialized models: VHM-7B~\citep{pang2025vhm}, GeoChat-7B~\citep{kuckreja2024geochat}, EarthDial-RGB/MS~\citep{soni2025earthdial}, and SkySenseGPT-7B~\citep{luo2024skysensegpt}. All models are evaluated using the same task instructions and output constraints, with their official checkpoints or inference interfaces.

\noindent\textbf{Evaluation Metrics.}
We report micro-accuracy within each capability and across
all QA pairs (Mic.), and task-averaged accuracy (Mac.).
Categorical tasks use exact matching, while PVC/PCC require
exact integer agreement. TAE/PAC allow the larger of 100
absolute or 30\% relative error, PCE allows one percentage
point, and energy tasks allow the larger of one-unit
absolute or 25\% relative error.
Grounding requires equal cardinality and complete
set matching: boxes match at IoU $\geq 0.7$ or normalized
coordinate deviation $\leq 0.1$, and polygons at
IoU $\geq 0.7$ after $128\times128$ rasterization.

We additionally report box/mask mIoU and numerical MAE
over valid numerical predictions, in instances (PVC/PCC),
$10^5$ m$^2$ (TAE/PAC), percentage points (PCE),
$10^4$ MWh/year (Elec.), $10^4$ tCO$_2$/year (CO$_2$),
and $10^4$ tons/year (Coal). Elec. averages the MAEs
of AGE, CGE, and LGE with equal weights.

\begin{figure}[t]
  \centering
  \includegraphics[width=1.0\linewidth]{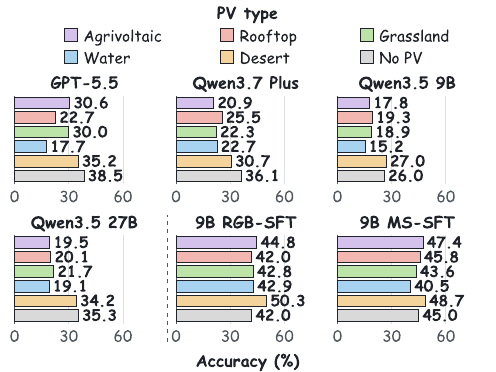}
  \caption{Type-wise performance of VLMs across PV categories in HelioBench.}
  \label{fig:pv_types}
\end{figure}

\begin{figure*}[t]
  \centering
  \includegraphics[width=1.0\linewidth]{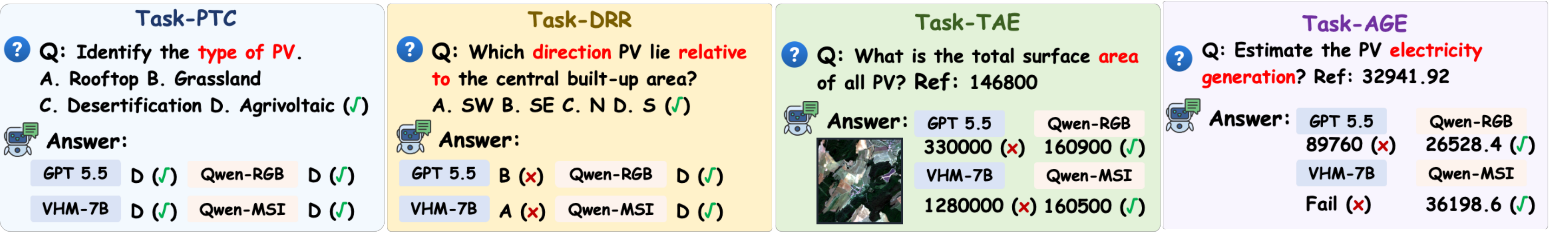}
  \caption{Qualitative comparison across tasks.}
  \label{fig:case}
\end{figure*}

\subsection{Comparative Results}

\begin{table*}[t]
\centering
\footnotesize
\setlength{\tabcolsep}{1.8pt}
\renewcommand{\arraystretch}{1.08}
\begin{tabular*}{\textwidth}{
    @{\extracolsep{\fill}}l
    c cccc ccc ccc cccc cc @{}
}
\toprule
& \multicolumn{1}{c}{\textbf{SU}}
& \multicolumn{4}{c}{\textbf{QA}}
& \multicolumn{3}{c}{\textbf{SG}}
& \multicolumn{3}{c}{\textbf{TU}}
& \multicolumn{4}{c}{\textbf{ER}}
& \multicolumn{2}{c}{\textbf{Overall}} \\
\cmidrule(lr){2-2}
\cmidrule(lr){3-6}
\cmidrule(lr){7-9}
\cmidrule(lr){10-12}
\cmidrule(lr){13-16}
\cmidrule(lr){17-18}
\textbf{Method}
& Acc$\uparrow$
& Acc$\uparrow$ & PVC$\downarrow$ & TAE$\downarrow$ & PCE$\downarrow$
& Acc$\uparrow$ & Box$\uparrow$ & Mask$\uparrow$
& Acc$\uparrow$ & PCC$\downarrow$ & PAC$\downarrow$
& Acc$\uparrow$ & Elec.$\downarrow$ & CO$_2$$\downarrow$ & Coal$\downarrow$
& Mic.$\uparrow$ & Mac.$\uparrow$ \\
\midrule

\multicolumn{18}{l}{\textit{Zero-shot Qwen3.7-Plus models}} \\
PCCs
& 42.1 & 23.9 & 2.29 & 4.25 & 2.54
& 16.4 & 4.4 & \underline{7.6}
& 32.4 & 3.05 & 5.18
& 5.7 & 8.02 & 5.12 & 2.63
& 23.1 & 19.9 \\
SIPs
& 48.1 & 24.8 & 1.97 & 3.90 & 2.74
& 18.8 & \underline{7.8} & \textbf{8.3}
& 34.9 & 3.04 & \underline{4.78}
& 4.5 & 8.26 & 5.04 & 2.66
& 25.6 & 21.9 \\
\midrule

\multicolumn{18}{l}{\textit{Fine-tuned Qwen3.5-9B models}} \\
Projection
& \underline{79.8} & 43.4 & \textbf{1.53} & 2.52 & 0.80
& 23.6 & 7.0 & 7.2
& \underline{36.0} & \underline{2.87} & 4.94
& 20.0 & 7.57 & 4.19 & 1.99
& 39.5 & 33.1 \\
Grouping
& \textbf{82.1} & \underline{46.2} & \textbf{1.53}
& \underline{2.41} & \underline{0.75}
& \underline{23.9} & 7.4 & 7.2
& 33.0 & 2.88 & 4.93
& \underline{25.1} & \underline{6.26}
& \underline{3.69} & \underline{1.84}
& \underline{40.9} & \underline{34.5} \\
Gating
& 78.0 & \textbf{60.2} & \underline{1.61}
& \textbf{1.36} & \textbf{0.45}
& \textbf{37.5} & \textbf{29.4} & 6.5
& \textbf{51.1} & \textbf{2.53} & \textbf{3.49}
& \textbf{34.9} & \textbf{4.76}
& \textbf{2.69} & \textbf{1.35}
& \textbf{50.7} & \textbf{45.6} \\
\bottomrule
\end{tabular*}

\caption{Effect of multispectral integration strategies
on HelioBench. PCCs and SIPs denote pseudo-color composites
and spectral-index priors, respectively.
Metrics follow Table~\ref{tab:heliobench_main_results}.
Best and second-best results are bolded and underlined.}
\label{tab:msi_ablation}
\end{table*}

\noindent\textbf{Domain gap for energy scenarios.}
Table~\ref{tab:heliobench_main_results} presents the comprehensive evaluation on HelioBench. A substantial domain gap remains for photovoltaic assessment. Among zero-shot models, GPT-5.5 achieves the highest overall accuracy of 30.9\%, while most general-purpose VLMs remain below 26\%. Although these models perform reasonably on coarse scene recognition and categorical change understanding, their accuracy declines markedly on quantitative estimation, spatial grounding, and energy reasoning. This contrast suggests that generic multimodal competence does not readily transfer to PV-specific measurement and application-oriented reasoning.

\noindent\textbf{Model scaling provides limited gains.}
Within the Qwen3.5 family, increasing the model size from 9B to 27B improves the overall accuracy from 23.0\% to 25.0\%, whereas the 35B-A3B variant provides no further improvement. Larger models therefore offer only modest and task-dependent benefits, indicating that parameter scaling alone cannot compensate for the lack of photovoltaic-oriented visual and instructional supervision.

\noindent\textbf{Remote-sensing VLMs still struggle with PV tasks.}
Despite their remote-sensing pretraining, specialized models obtain substantially lower overall scores than general-purpose VLMs. More notably, these models frequently produce invalid output structures, omit required targets, or refuse to answer, resulting in missing evaluations for several tasks. This failure pattern is particularly pronounced among remote-sensing-specialized models and exposes a weakness beyond visual representation: existing RS VLMs often lack the instruction-following reliability required by structured multi-task evaluation. Their limited PV-related pretraining data and predominantly perception-oriented objectives may further restrict transfer to temporal, quantitative, and energy-grounded tasks.

\noindent\textbf{Domain-specific fine-tuning substantially narrows the gap.}
Fine-tuning Qwen3.5-9B and InternVL3.5-8B on the HelioBench Instruct set yields consistent improvements across all five capability dimensions: for Qwen3.5-9B, micro-accuracy rises from 23.0\% to 49.9\% with RGB and 50.7\% with MSI, while macro-accuracy increases from 19.3\% to 43.8\% and 45.6\%, respectively. Multispectral fine-tuning provides additional gains on several scene, temporal, grounding, and energy tasks, although the improvements are not uniform across models or task categories. We provide a detailed analysis of the contribution of multispectral information in the following subsection.

\begin{figure}[t]
  \centering
  \includegraphics[width=1.0\linewidth]{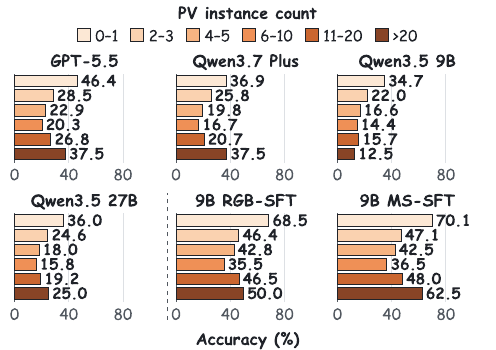}
  \caption{Accuracy across PV instance-count ranges.}
  \label{fig:count_density}
\end{figure}

\begin{figure}[t]
  \centering
  \includegraphics[width=0.94\linewidth]{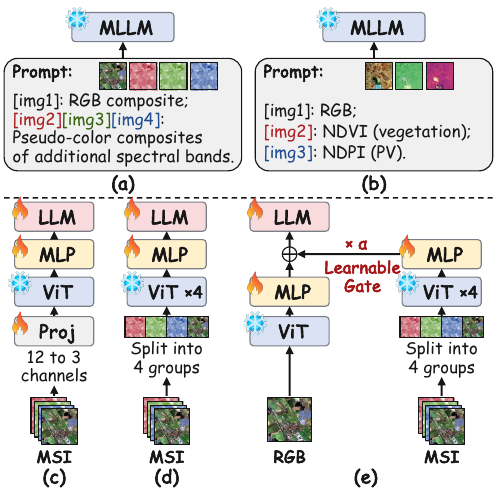}
  \caption{Multispectral strategies: (a) pseudo-color prompting, (b) spectral-index prompting, (c) projection, (d) grouping, (e) gating. Flame: trainable; snowflake: frozen.}
  \label{fig:sgs}
\end{figure}

\subsection{Detailed Analysis}

\noindent\textbf{Performance variation across PV types.}
VLM performance varies substantially across PV types because different deployment environments present distinct spatial patterns and background interference. As shown in Fig.~\ref{fig:pv_types}, GPT-5.5 performs relatively well on desert PV and no-PV scenes, but degrades markedly on water-associated installations. This disparity may arise from the greater visual ambiguity and structural diversity of PV systems deployed over aquatic environments. Domain-specific fine-tuning considerably improves performance across all categories and reduces such inter-category variation. In particular, MSI-fine-tuned Qwen3.5-9B achieves consistently strong results, ranging from 40.5\% to 48.7\% across the six categories, demonstrating more balanced generalization over heterogeneous PV deployment scenarios.

\noindent\textbf{Qualitative case study.}
Fig.~\ref{fig:case} compares representative models across PV type classification, spatial-relation reasoning, area estimation, and energy reasoning.
The fine-tuned Qwen models correctly identify the PV type and spatial relation, while producing area estimates substantially closer to the reference than the zero-shot baselines.
Their improved measurements further support correct annual-generation estimates, indicating that the HelioBench Instruct set enhances both PV-oriented grounding and numerical assessment.
The case also illustrates error propagation in multi-step reasoning. GPT-5.5 overestimates both PV area and annual generation, illustrating potential error propagation from visual measurement to energy reasoning.
In contrast, VHM-7B fails to provide a valid response. These observations suggest that reliable energy assessment requires both domain-specific supervision for accurate visual measurement and sufficient general instruction-following capability to complete the subsequent reasoning process.

\noindent\textbf{Performance variation across PV density.}
Fig.~\ref{fig:count_density} compares GPT-5.5 and Qwen-family models across PV instance-count ranges. Zero-shot accuracy generally decreases with increasing density, with all models performing best on scenes containing at most one installation and degrading once the count exceeds three. GPT-5.5 remains the strongest zero-shot model, while increasing Qwen model size provides only limited robustness gains. Fine-tuning substantially improves all density ranges, particularly in dense scenes, with MSI-fine-tuned Qwen3.5-9B achieving the strongest overall performance. These results indicate that task-specific supervision contributes more to reliable PV counting than model scaling, while spectral information offers additional but modest benefits.

\noindent\textbf{Value of multispectral information.}
Fig.~\ref{fig:sgs} summarizes two ways of exploiting multispectral imagery: training-free multi-image inference and supervised fine-tuning. The former combines RGB images with pseudo-color composites or spectral-index priors, including NDVI for separating vegetation and NDPI for highlighting PV targets through their short-wave infrared responses~\citep{zeng2025global}.
 The latter adopts Projection, Grouping, and Gating strategies, with Grouping following the multi-branch design of EarthDial.
 As shown in Tab.~\ref{tab:msi_ablation}, additional spectral views do not
consistently improve zero-shot performance, although
spectral-index priors benefit spatial grounding.
Under fine-tuning, Projection and Grouping underperform
the RGB baseline, whereas Gating improves temporal
and energy reasoning.
For Qwen3.5-9B, MSI improves 14 of the 23 tasks,
particularly in temporal understanding and energy
reasoning. These results suggest that complementary
spectral cues can benefit PV assessment, although
their effectiveness depends on task requirements
and spectral fusion strategies.

\section{Conclusion}

We introduce \textbf{HelioBench}, a multispectral RS vision-language benchmark for global photovoltaic assessment and energy reasoning. Built from 6,374 multispectral images, HelioBench comprises 23 tasks across five capability dimensions, connecting PV perception and grounding with quantitative, temporal, and energy-oriented assessment. Evaluating 13 general-purpose and remote-sensing VLMs reveals a clear gap between recognizing PV patterns and producing reliable energy-relevant answers, particularly in quantitative estimation, fine-grained grounding, dense-scene counting, and structured reasoning. Fine-tuning on the HelioBench Instruct set narrows this gap and improves performance across PV categories. The benefits of additional spectral bands depend on how they are represented and integrated. Future work will explore more sensors, resolutions, temporal settings, and multispectral reasoning strategies.

\section*{Acknowledgments}
This study was funded by the National Natural Science Foundation of China (Grant Nos.~42671469 and 42601592).

\bibliography{refs}

\end{document}